\documentclass[10pt,twocolumn]{article}
\usepackage[margin=0.72in]{geometry}
\usepackage{graphicx,booktabs,amsmath,amssymb,microtype,xcolor,ragged2e}
\usepackage[hidelinks]{hyperref}
\usepackage[font=small,skip=3pt]{caption}
\hypersetup{
  pdfauthor={Yaser Kord},
  pdftitle={Oracle Heterogeneity Is Not Contextual Learnability: A Pre-Action
            Authorization Gate for Small-Data Clinical Policies (archive
            version with sequential extension)},
  pdfsubject={Authorizing contextual adaptation in small-data clinical
              measurement allocation},
  pdfkeywords={contextual bandits, personalization, authorization, leakage,
               MIMIC-IV, small data}
}

\title{\vspace{-2.4em}\textbf{Oracle Heterogeneity Is Not Contextual
Learnability}\\[0.2em]
\large A Pre-Action Authorization Gate for Small-Data Clinical Policies}
\author{\normalsize Yaser Kord\\[0.1em]
\small Freiburg Center for Data Analysis, Modeling and AI (FDMAI), University of Freiburg, Freiburg, Germany\\
\small\texttt{yaser.kord@fdm.uni-freiburg.de}}
\date{}

\begin{document}
\maketitle
\vspace{-2.0em}

\begin{abstract}
\noindent
Before fitting a contextual policy one should ask whether the available
pre-action information supports acting differently for different patients. The
statistic naturally reached for is the \emph{row-wise oracle gap}
$\Delta_{\mathrm{row}}$: the value of a per-patient oracle minus that of the
best single global action. It is a functional of the reward matrix alone and
never reads the context, so by Jensen's inequality it is positive whenever
rewards vary within a row --- and across nine controlled regimes it authorizes
in \emph{every} replication, including $200/200$ where there is no contextual
structure at all. It is therefore invalid as an authorization criterion. We replace
it with the achieved value $\Delta_{\mathrm{learn}}$ of a declared policy
fitted out-of-fold, bounded in \emph{absolute} reward units against a margin
declared before evaluation. That criterion authorizes $0/200$ (exact 95\% CI $[0.000,0.018]$) under zero
structure and pure noise, $0/100$ under vanished structure, reversed structure
and injected leakage, and $100/100$ under strong linear and \emph{nonlinear}
structure. On a retrospective simulated information-reveal benchmark of
51{,}839 MIMIC-IV ICU stays, a provenance gate rejected 8 of 11 candidate
context columns before any modelling and no declared contextual policy achieved
a positive lower bound: the controller retained the global policy. There
$\Delta_{\mathrm{row}}=+0.029$, indistinguishable from its
covariance-preserving null of $+0.029$, where a naive independent-Gaussian null
would have given $+0.474$. A frozen
sequential extension likewise retained the best fixed budget-feasible schedule
on the clinical benchmark and selected boosted fitted-Q over Dueling Double DQN
on positive controls, showing that authorization can prevent unsupported escalation to deep
reinforcement learning.
\end{abstract}

\section{The authorization question}

A hospital considering a contextual policy for a repeated decision faces a
question that precedes algorithm choice: \emph{does the information available
at decision time support acting differently for different patients?} If it does
not, the correct deployment is a single global policy, and a contextual learner
adds estimation variance and operational risk for nothing. The
contextual-bandit literature asks which algorithm attains lower regret
\emph{given} that context matters; whether to contextualize at all is usually
settled by assumption.

The obvious way to settle it empirically is to measure how much a per-patient
oracle would gain over the best single action. Write $r_{ia}$ for the reward of
action $a$ on patient $i$, and
\begin{equation}
\Delta_{\mathrm{row}}
  = \frac{1}{N}\sum_i \max_a r_{ia} \;-\; \max_a \frac{1}{N}\sum_i r_{ia}.
\label{eq:drow}
\end{equation}
Authorize personalization when a lower confidence bound on
$\Delta_{\mathrm{row}}$ clears a predeclared margin.

\textbf{This statistic is non-specific for contextual learnability, and
therefore invalid as an authorization criterion.} It remains entirely valid for
what it is: an exactly computable upper bound on individualized
full-information value, and a measure of row-wise reward variation. Our
contribution is to separate those roles, quantify how badly conflating them
fails, and give the replacement.

\section{Related work}

\textbf{Contextual bandits and measurement allocation.} Contextual bandit
formulations of personalized decisions are standard since
\cite{li2010contextual}, and have been applied to clinical measurement
scheduling: \cite{chang2019dynamic} use deep RL to choose which laboratory
measurements to order under a budget, cutting measurement volume by 31\% at
equal predictive performance. Our benchmark is of that family, but the question
we ask precedes it, and on our data the answer is negative --- the case such
methods are rarely asked to report. \cite{gottesman2019guidelines} argue that
healthcare RL needs stronger evidentiary standards; a pre-deployment
authorization test is one concrete instance.

\textbf{Effect heterogeneity.} Testing whether an effect varies across subjects
is long established \cite{crump2008nonparametric,wager2018estimation} and
shares our concern that apparent variation may be noise, but those tests
concern a contrast between \emph{fixed} arms, whereas authorization concerns an
\emph{action-selection rule} under a budget at a given sample size. Our
zero-signal result is their null in decision-theoretic form: heterogeneity in
$\arg\max_a r_{ia}$ is not evidence of heterogeneity in
$\mathbb{E}[r_{ia}\mid x_i]$.

\textbf{Policy learning and evaluation.} Empirical welfare maximization
\cite{kitagawa2018who} and policy learning from observational data
\cite{athey2021policy} estimate a treatment rule and bound its regret; doubly
robust evaluation \cite{dudik2011doubly} and cross-fitting
\cite{chernozhukov2018double} supply the machinery we use to score a candidate
policy, and high-confidence policy improvement \cite{thomas2015high} shares our
insistence on a one-sided guarantee before deployment. Our contribution is not
an estimator: it is that the quantity reached for \emph{before} any of this
machinery answers a different question. $\Delta_{\mathrm{row}}$ is exactly
computable from $R$, but the portion of row-wise variation predictable from $X$
--- all a contextual policy can capture --- is not identifiable from $R$ alone.

\textbf{Leakage.} Leakage taxonomies \cite{kaufman2012leakage} and the survey
of \cite{kapoor2023leakage}, which found leakage affecting 294 papers across 17
fields, concern predictors encoding the outcome or the future. Our provenance
gate applies the same discipline to the \emph{action}: because the action
determines what is observed, a feature can be perfectly legitimate as a
predictor and still inadmissible as \emph{context}. That failure mode is not
hypothetical for us. This work began when an earlier study of ours reported a
significant, replicated linear-to-nonlinear crossover on a predecessor of this
benchmark; 20 of its 50 context dimensions turned out to summarise laboratory
variables whose observation the action itself controlled, and the result was
withdrawn. Gate 0 exists because no downstream statistic caught it.

\section{Why the row-wise gap cannot authorize}

Equation~\eqref{eq:drow} is a functional of $R$ alone. By Jensen's inequality,
$\mathbb{E}[\max_a r_{ia}] \ge \max_a \mathbb{E}[r_{ia}]$, strictly whenever
$r_i$ has non-degenerate within-row variation. The gap is therefore positive
when rewards differ across patients for \emph{any} reason: context-driven
heterogeneity, unmodelled patient-level variation, or estimation noise in $R$
itself. The same objection applies to the companion criterion, the fraction of
patients whose optimal action differs from the global best.

\textbf{Specifying the null.} ``Matched noise'' is not reproducible without
saying what is held fixed, and the row-wise maximum is sensitive to exactly the
dependence a careless null discards. We report three. The
\textsc{context-decoupled residual-row} null (primary) resamples residuals
$r_{ia}-\bar r_{\cdot a}$ as \emph{whole rows}, preserving per-action means and
variances, cross-action covariance, heteroscedastic row effects and
patient-level shared noise, breaking only the row-to-context pairing.
\textsc{gaussian} draws each cell independently, destroying cross-action
covariance; \textsc{rowperm} permutes observed rows across patients.

\begin{figure}[t]
\centering
\includegraphics[width=0.74\columnwidth]{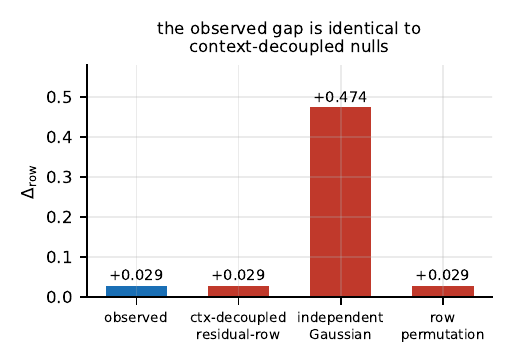}
\caption{The observed row-wise gap against three nulls. It is
indistinguishable from the context-decoupled residual-row null ($+0.029$
versus $+0.029$); the independent-Gaussian null is sixteen times larger, and
the row-permutation null is \emph{exactly} equal, because a within-row
statistic cannot see the row-to-context pairing it is asked to certify.}
\label{fig:noise}
\end{figure}

The choice matters more than it appears (Fig.~\ref{fig:noise}). On our
benchmark the observed $\Delta_{\mathrm{row}}=+0.029$ is statistically
indistinguishable from the context-decoupled residual-row null, $+0.029$: the row-wise gap
is, to measurement precision, exactly what structureless noise produces. The
\textsc{gaussian} null instead sits at $+0.474$, sixteen times higher --- by
discarding the positive cross-action covariance of this data it inflates the
row-wise maximum enormously, and would have made the observed gap look
reassuringly \emph{small}. \textsc{rowperm} returns $+0.029$ exactly, because
$\Delta_{\mathrm{row}}$ is a within-row statistic and cannot see the
row-to-context pairing it is asked to certify. That invariance is the cleanest statement of the problem, and it settles
$\Delta_{\mathrm{row}}$'s role: it is at most an \emph{optional zero-headroom
exclusion diagnostic}. If $\Delta_{\mathrm{row}} \approx 0$ there is no
full-information headroom and one may stop cheaply; if it is positive it
licenses nothing, and no comparison against a context-decoupled null can change
that, since the statistic is invariant to exactly that permutation. The
achieved-value gate is the first positive evidentiary gate.

\section{The corrected criterion}

Authorization must rest on value a policy \emph{restricted to the context} can
actually obtain out of sample. We fit one reward model per action on
out-of-fold patients, act greedily under the budget, and score the resulting
policy exactly on held-out patients using the full reward matrix. Folds are
patient-disjoint.

Cross-fitting alone does not remove every winner's curse: it does so only if
the model class, its hyperparameters and the decision threshold are fixed
without reference to the evaluation folds. We therefore select between the two
candidate learners on an \emph{inner} split of each training fold, so the
comparison never touches the data that scores the winner; single-learner
variants are reported as pre-declared sensitivity analyses, not as a selection.
Writing $\hat\pi$ for the resulting policy, $g$ for the best global action, and
declaring the margin $\delta_{\min}$ before evaluation,
\begin{equation}
\Delta_{\mathrm{learn}} = \tfrac{1}{N}\textstyle\sum_i
  \big[r_{i\hat\pi(x_i)} - r_{ig}\big],
\end{equation}
\vspace{-1.3em}
\begin{center}\small
\begin{tabular}{@{}ll@{}}
$\mathrm{LCB}_{95}(\Delta_{\mathrm{learn}}) > \delta_{\min}$
  & \textsc{use contextual policy}\\
$\mathrm{UCB}_{95}(\Delta_{\mathrm{learn}}) < \delta_{\min}$
  & \textsc{use global policy}\\
otherwise & \textsc{insufficient evidence}\\
\end{tabular}
\end{center}
We declare $\delta_{\min}=0.005$ reward units before final evaluation and
report sensitivity over $\{0,\,0.005,\,0.01\}$. The complete controller is
\[
\small
\begin{cases}
\textsc{invalid design} & \text{provenance fails,}\\
\textsc{personalize} & \mathrm{LCB} > \delta_{\min}\ \text{and stability
  holds,}\\
\textsc{global policy} & \mathrm{UCB} < \delta_{\min},\\
\textsc{insufficient} & \text{otherwise.}
\end{cases}
\]

\textbf{What training sees.} This benchmark is a supervised-to-bandit
conversion, so we state the firewall explicitly: policy and reward models are
fitted from the \emph{full} reward vector on development-fold patients, and
evaluation-fold counterfactual rewards are opened only after predictions are
frozen. This is full-information training, not logged bandit feedback --- a
materially easier problem, so a refusal is not an artifact of a harder setting.

\textbf{The comparator.} Our primary comparator is the best single global
action on the scoring rows --- the \emph{strongest} non-contextual competitor,
deliberately conservative: beating a poorly estimated global action argues for
estimating it better, not for personalizing. The deployment-realistic
alternative, one global action frozen on a disjoint development set, is
operationally more faithful but anti-conservative: with a small development set
it raises false authorization from $0/200$ to $14/200$ (pure noise) and $0/100$
to $3/100$ (leakage). On the real benchmark, whose development set is large,
the two agree exactly.

\textbf{The bound is on absolute gain, deliberately.} A natural alternative is
to require some fraction of the oracle headroom, but that denominator is the
statistic we have just rejected: it is largely maximization noise, so any
threshold expressed as a percentage of it is uninterpretable. This applies to
headline numbers of the form ``captured $X\%$ of available headroom'' generally.

\section{Provenance is a precondition}

Every candidate feature must declare when its value became knowable; anything
not established as knowable strictly before the cutoff $t_0$ is rejected, under
four reasons: action-generated, post-cutoff, action-dependent missingness, and
outcome-derived. Applied to our own cohort this rejected 8 of 11 columns
\emph{before any modelling}, by reading construction code rather than values.
Comorbidity flags came from ICD codes of the admission being predicted, assigned
at discharge; a nephrotoxic flag used any prescription anywhere in the
admission; a baseline eGFR came from the first creatinine \emph{in the stay},
both post-cutoff and derived from a laboratory value the action controls.

\begin{table}[t]
\centering\small
\setlength{\tabcolsep}{4pt}
\begin{tabular}{@{}lrrr@{}}
\toprule
flag & as cached & pre-action & agreement \\
\midrule
hypertension  & 43.6\% & 17.5\% & 60.4\% \\
nephrotoxic   & 56.4\% & 22.3\% & 65.9\% \\
diabetes      & 28.5\% & 10.7\% & 80.2\% \\
heart failure & 23.9\% & \phantom{0}7.5\% & 80.9\% \\
CKD           & 18.0\% & \phantom{0}7.6\% & 86.9\% \\
\bottomrule
\end{tabular}
\caption{Each flag as distributed with the cohort, versus the same clinical
concept rebuilt to be knowable before $t_0$ (comorbidities from prior
\emph{completed} admissions, exposure with $\text{starttime}<t_0$), and the
fraction of stays on which the two agree. None of these are exotic errors: each
is a column an analyst would reach for by name, and none is visible from the
values alone.}
\label{tab:prov}
\end{table}

\begin{figure}[t]
\centering
\includegraphics[width=0.94\columnwidth]{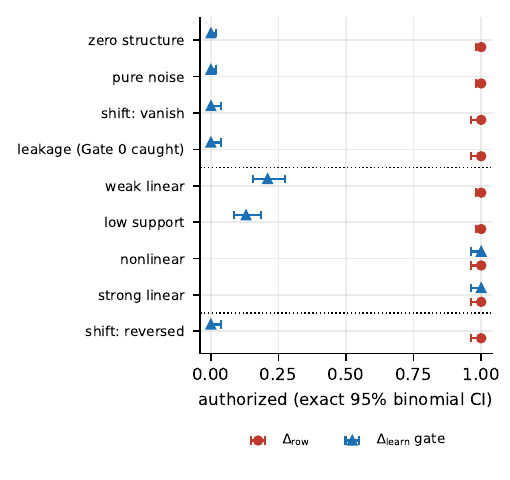}
\caption{Authorization rate by regime with exact binomial intervals. Bands, top
to bottom: no contextual value to find; contextual value present; value present
but not transferable, where refusal is correct. $\Delta_{\mathrm{row}}$
authorizes everywhere, including where there is nothing to find; the
achieved-value gate separates the bands.}
\label{fig:oc}
\end{figure}

\section{Benchmark}

\textbf{This is a retrospective simulated information-reveal benchmark, not a
model of real test ordering.} It does not represent whether a test would be
ordered, turnaround time, intervention effects, workflow, or causal patient
outcomes. For the primary PREACT-GATE analysis, full reward vectors are
available on development-fold patients, while evaluation-fold counterfactual
rewards are opened only after policy predictions are frozen. The sequential RL
extension instead trains from selected transitions only.

\textbf{Timeline.} $[0,t_0)$ pre-action window, all the policy may see;
decision at $t_0=6$\,h; $(t_0,t_1]$ reveal window with $t_1=12$\,h, in which the
chosen action determines which laboratory group is revealed; $(t_1,24]$ outcome
window. Six nested schedules with per-panel costs; the budget is
$1.25\times$ the best global action's own spend, so no oracle information enters
it. Because the outcome is measured strictly after the reveal window, revealing
a laboratory value cannot define the label it predicts. 51{,}839 MIMIC-IV
\cite{johnson2023mimic} ICU stays; 115 pre-action context dimensions, all
declared and enforced.

\section{Results}

\textbf{Operating characteristic.} $\Delta_{\mathrm{row}}$ and action
heterogeneity authorize in every replication of every regime --- $200/200$
where there is no contextual structure at all. The achieved-value gate
authorizes $0/200$ under zero structure and $0/200$ under pure noise (exact CI
$[0.000,0.018]$), and $0/100$ under vanished structure, reversed structure and
injected leakage $[0.000,0.036]$, while reaching $100/100$ under both strong
linear and nonlinear structure $[0.964,1.000]$ (Table~\ref{tab:oc}). Under low
support it almost never asserts \textsc{use global} ($2/200$): it withholds
$172/200$, and its $26/200$ authorizations are true positives. That separation
--- evidence of \emph{no} value versus \emph{insufficient} evidence --- the
reward-matrix criteria cannot express.

\begin{table}[t]
\centering\footnotesize
\setlength{\tabcolsep}{3pt}
\begin{tabular}{@{}lrrrrr@{}}
\toprule
& source & transf. & $\Delta_{\mathrm{row}}$ & \multicolumn{2}{c}{$\Delta_{\mathrm{learn}}$ gate}\\
\cmidrule(l){5-6}
regime & value & gain & auth. & person. & glob./insuf.\\
\midrule
zero structure  & 0.000 & \phantom{$-$}0.000 & 200/200 & \textbf{0/200} & 145\,/\,55\\
pure noise      & 0.000 & \phantom{$-$}0.000 & 200/200 & \textbf{0/200} & 93\,/\,107\\
shift: vanished & 0.110 & \phantom{$-$}0.000 & 100/100 & \textbf{0/100} & 56\,/\,44\\
leakage         & 0.000 & \phantom{$-$}0.000 & 100/100 & \textbf{0/100} & 69\,/\,31\\
\midrule
weak linear     & 0.039 & \phantom{$-$}0.039 & 200/200 & 42/200 & 2\,/\,156\\
low support     & 0.215 & \phantom{$-$}0.214 & 200/200 & 26/200 & 2\,/\,172\\
nonlinear       & 0.157 & \phantom{$-$}0.157 & 100/100 & \textbf{100/100} & 0\,/\,0\\
strong linear   & 0.220 & \phantom{$-$}0.220 & 100/100 & \textbf{100/100} & 0\,/\,0\\
\midrule
shift: reversed & 0.220 & $-$0.279 & 100/100 & \textbf{0/100} & 100\,/\,0\\
\bottomrule
\end{tabular}
\caption{Authorizations, exact 95\% binomial intervals in the text. \emph{Source
value} is contextual value in the development distribution; \emph{transferable
gain} is what a rule carrying the source relationship actually achieves on the
evaluation rows. The two coincide except under shift --- and in the reversed
regime the target retains strong structure ($0.220$) while nothing transfers
($-0.279$), so refusing is correct, not a false negative. The last column gives
the remaining two decisions, \textsc{use global}\,/\,\textsc{insufficient
evidence}: distinguishing evidence of \emph{no} value from \emph{insufficient}
evidence is part of what the controller provides. Action heterogeneity equals
$\Delta_{\mathrm{row}}$ in every cell and is omitted.}
\label{tab:oc}
\end{table}

\begin{figure}[t]
\centering
\includegraphics[width=0.78\columnwidth]{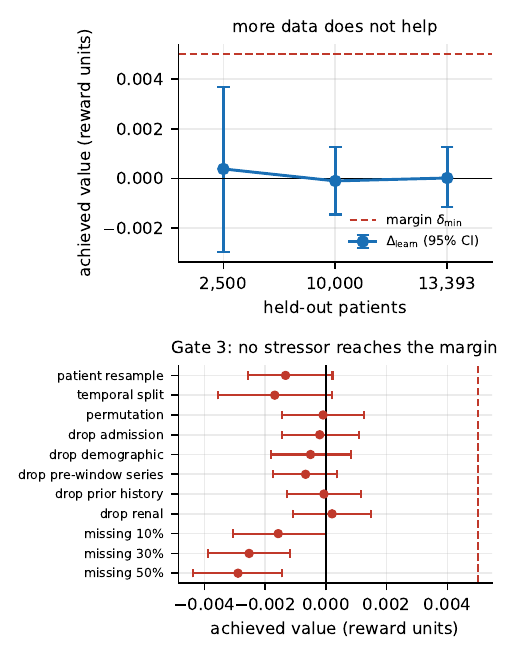}
\caption{Real benchmark in absolute reward units. Top: achieved value does not
grow with sample size and never approaches $\delta_{\min}$. Bottom: no Gate-3
stressor reaches the margin.}
\label{fig:real}
\end{figure}

\textbf{Leakage.} Gate 0 rejected the post-action columns in $100/100$
replications. Had they survived, the achieved-value gate would have authorized
$100/100$ with $\Delta_{\mathrm{learn}}=+0.602$ on data containing \emph{zero}
contextual structure. A valid statistical criterion is no defence against an
invalid feature set.

\textbf{Margin sensitivity.} At $\delta_{\min}\in\{0,0.005,0.01\}$ the
zero-structure and pure-noise regimes authorize $0/200$ at every setting,
while the strong and nonlinear regimes authorize $100/100$ throughout. Only the
near-margin regimes move materially: weak linear $62/200 \to 42/200 \to
22/200$ and low support $32/200 \to 26/200 \to 23/200$. That is what a margin
is for.

\begin{table}[t]
\centering\small
\setlength{\tabcolsep}{4pt}
\begin{tabular}{@{}lrrrr@{}}
\toprule
regime & source & transf. & Gate 2 & after Gate 3 \\
\midrule
strong linear   & 0.219 & \phantom{$-$}0.219 & 30/30 & \textbf{30/30} \\
nonlinear       & 0.157 & \phantom{$-$}0.157 & 30/30 & \textbf{30/30} \\
zero structure  & 0.000 & \phantom{$-$}0.000 & \phantom{0}0/30 & \phantom{0}0/30 \\
pure noise      & 0.000 & \phantom{$-$}0.000 & \phantom{0}0/30 & \phantom{0}0/30 \\
shift: reversed & 0.219 & $-$0.276 & \phantom{0}0/30 & \phantom{0}0/30 \\
\bottomrule
\end{tabular}
\caption{Gate 3 positive control. Each cell counts \emph{independent task
replications} in which the regime was authorized and, for the Gate 3 column,
survived \emph{every} stressor. A controller that always refused would pass
every stressor on a negative benchmark, so stability must be shown to preserve
genuine structure too.}
\label{tab:g3}
\end{table}

\textbf{Gate 3 must also preserve.} A controller that always refuses passes
every stability test on a negative benchmark, so we ran Gate 3 on tasks with
known recoverable structure, 30 replications each. Strong linear and nonlinear
structure survive patient resampling, family ablation and the permutation
control $30/30$; zero, pure noise and reversed shift are struck down $0/30$
(Table~\ref{tab:g3}): stability adds a check without destroying sensitivity.

\textbf{Real benchmark.} $\Delta_{\mathrm{row}}=+0.029$ and 75.5\% of patients
have a budget-feasible optimum differing from the global best, so both
reward-matrix criteria authorize comfortably. The achieved value is $+0.00002$
at 13{,}393 held-out patients, 95\% CI $[-0.00114,+0.00129]$, and does not grow
with sample size ($+0.00039$, $-0.00009$, $+0.00002$ at 2{,}500, 10{,}000 and
13{,}393). All three learner settings agree; the classifier variant is
significantly \emph{negative} at the two larger sizes. Every Gate-3 stressor
lies below the margin (Fig.~\ref{fig:real}). At $\delta_{\min}=0.005$ the
verdict is \textsc{use global policy}; at $\delta_{\min}=0$ it is
\textsc{insufficient evidence}, since the interval straddles zero --- a
distinction the declared margin exists to make.

\textbf{PREACT-GATE did not authorize personalization for the declared context
and learner classes.} We do not claim it was ``correct'' to refuse: on real
data the true contextual value is unknown, and correctness is established only
in the synthetic regimes.

\paragraph{Sequential policy-class escalation.} In a frozen extension, a valid
short-horizon acquisition MDP showed apparent oracle headroom of
$+0.0281$, indistinguishable from a context-decoupled null
of $+0.0283$; Dueling Double DQN underperformed the best
fixed budget-feasible schedule (LCB $-0.0096$). On nonlinear
delayed controls both DQN ($+0.1089$) and boosted fitted-Q
($+0.2076$) learned useful policies, but DQN did not exceed the
simpler model (difference LCB $-0.1155$). The controller
therefore retained the fixed schedule on MIMIC-IV and authorized boosted
fitted-Q, not deep RL, on positive controls (Appendix~\ref{app:seq}).

\section{Limitations}

Authorization is always relative to a declared policy class: a more flexible
learner might recover value a linear one cannot, so we report the class with
the decision; the nonlinear regime shows the gate is not merely confirming its
own functional form, but does not establish behaviour for arbitrary classes.
The temporal split is an ordering check, not prospective validation, because
MIMIC-IV shifts dates per patient. The gate is conservative by construction: it
withholds when value exists but is unreachable at the available sample size,
which is correct for a deployment decision but is not a test of whether
contextual value exists in principle. Under
heavy reward noise its ability to positively certify \textsc{use global}
degrades ($93/200$, the remainder \textsc{insufficient evidence}), though it
never false-authorizes. Training is full-information rather than logged bandit feedback, which makes
the learning problem easier than deployment would be. The primary comparator is
the strongest non-contextual competitor, which is conservative by design; a
deployment-frozen comparator estimated on little data authorizes more often, and
we report both. The sequential extension is also retrospective and
simulator-bound; DQN's non-authorization establishes neither general deep-RL
inferiority nor absence of value in a different, prospectively validated
acquisition environment. Finally, our negative finding concerns this benchmark
and this context set; it does not show that clinical measurement allocation is
never personalizable.

\section{Conclusion}

Row-wise oracle gaps and optimal-action heterogeneity are functions of the
reward matrix alone and can strongly authorize personalization under
structureless noise. Personalization should instead be authorized only when a
declared context-using policy achieves stable, out-of-fold absolute gain over a
global policy, using temporally valid pre-action information. On a
reconstructed MIMIC-IV benchmark the row-wise oracle gap was positive but
indistinguishable from its covariance-preserving noise null, and no declared
contextual policy achieved a positive lower bound; the controller therefore
retained the global policy. The same hierarchy extended to sequential policy
classes: it retained the best fixed budget-feasible schedule on the clinical
benchmark and selected a simpler fitted-Q policy over Dueling Double DQN when
controlled sequential structure was recoverable.

\vspace{0.2em}
\noindent\footnotesize\textbf{Reproducibility.} All gates, both benchmarks and
the operating-characteristic study are implemented in the accompanying
repository with regression tests that pin the reported authorization counts.

\vspace{0.2em}
\noindent\textbf{Acknowledgments.} Funded by the Deutsche Forschungsgemeinschaft
(DFG, German Research Foundation) -- Project-ID 499552394 -- SFB 1597
(Y. Kord).

\bibliographystyle{abbrv}

\onecolumn
\appendix
\section{Sequential policy-class authorization}
\label{app:seq}

\subsection{Frozen-extension design}

All PREACT-GATE artifacts were hashed under SHA-256 before any extension work
and re-verified afterwards; no original result, table, figure or manuscript
source was changed, and the extension lives in a separate module
(\texttt{preact\_rl/}) and result directory (\texttt{reports/preact\_rl/}).

The sequential state contains only provenance-valid information: 142 dimensions comprising the pre-action context, the
summaries of groups \emph{already} acquired, the reveal mask, cumulative cost
and acquisition step. A group's values and its mask bit are zero until the
corresponding action reveals them. Actions are the four laboratory-group
acquisitions plus an explicit \textsc{stop}; already-acquired and
budget-infeasible actions are masked. Transitions are deterministic and
order-free --- the state depends on the \emph{set} acquired, not the order ---
over the complete 16-subset lattice. All fifteen
declared validity conditions passed. Budget violations were 0 across every run, synthetic and real,
enforced by masking at each step.

This remains a \textbf{retrospective simulated information-reveal task}. It does
not model whether a test would be ordered, turnaround time, intervention
effects, workflow, or causal patient outcomes.

\subsection{Policy classes}

The declared hierarchy, in increasing complexity: (i)~best fixed budget-feasible schedule;
(ii)~myopic one-step acquisition; (iii)~linear fitted-Q; (iv)~shallow boosted
fitted-Q; (v)~action-masked Dueling Double DQN
\cite{mnih2015human,vanhasselt2016deep,wang2016dueling}; and (vi)~an
evaluation-only sequential oracle used solely as an upper bound. \textbf{DQN is
a downstream candidate optimization method, not the authorization controller};
PREACT-GATE remains upstream and decides which class, if any, is justified.

\subsection{Primary sequential results}

\begin{table}[h]
\centering\footnotesize
\renewcommand{\arraystretch}{1.15}
\begin{tabular}{@{}p{3.2cm}p{3.5cm}p{3.2cm}p{3.5cm}l@{}}
\toprule
Regime & Sequential signal & Best fixed / simple comparator & DQN result & PREACT decision \\
\midrule
Reconstructed MIMIC-IV &
oracle +0.0281 (LCB +0.0267); null +0.0283 (p95 +0.0299) &
boosted -0.0086 (LCB -0.0120) &
-0.0068 (LCB -0.0096) &
\textsc{global schedule} \\
No sequential benefit (S0) &
none recoverable &
-0.0007 (LCB -0.0155) &
-0.0004 (LCB -0.0158) &
\textsc{global schedule} \\
Reward noise (S7) &
none recoverable &
-0.0007 (LCB -0.0155) &
-0.0004 (LCB -0.0158) &
\textsc{global schedule} \\
Unobservable at decision (S4) &
oracle +1.037; none recoverable &
+0.0121 (LCB -0.0218) &
+0.0028 (LCB -0.0318) &
\textsc{global schedule} \\
Linear delayed (S3) &
true +0.609; recoverable &
\textbf{+0.2838} (LCB +0.2603) &
+0.1595 (LCB +0.1359) &
\textsc{adaptive: boosted} \\
Nonlinear delayed, strengthened (S2) &
recoverable &
\textbf{+0.2076} (LCB +0.1843) &
+0.1089 (LCB +0.0872); vs boosted LCB -0.1155 &
\textsc{adaptive: boosted} \\
\bottomrule
\end{tabular}
\caption{Sequential policy-class authorization. All quantities are absolute
reward units relative to the best fixed budget-feasible schedule; LCB is a one-sided 95\%
patient-bootstrap lower bound. \textsc{adaptive: boosted} means an adaptive
policy \emph{was} authorized --- it does \emph{not} mean deep RL was
authorized. No regime authorized DQN.}
\label{tab:seqauth}
\end{table}

\paragraph{Small-data behaviour.} Across development sizes
$N_{\mathrm{dev}}\in\{500, 2000, 6000\}$ the DQN advantage over the best fixed
budget-feasible schedule never cleared the authorization margin: one-sided 95\%
lower bounds were $-0.0089$ at $N_{\mathrm{dev}}=500$, $+0.0006$ at $N_{\mathrm{dev}}=2000$, $-0.0096$ at $N_{\mathrm{dev}}=6000$, so $0/5$ seeds were authorized at every
size. At $N_{\mathrm{dev}}=2000$ the advantage was positive but below the
declared margin ($+0.0029$, LCB $+0.0006$),
which is a failure to justify escalation rather than a failure to learn.
Against the boosted fitted-Q model the lower bounds were likewise below
$\delta_{\mathrm{deep}}=0.0025$ at every size. Increasing the development size
did not change the authorization decision, and budget violations remained
0 throughout.

\subsection{Interpretation}

The extension evaluates \emph{policy-class escalation} rather than proposing a
new RL algorithm. PREACT-GATE selects the least complex class whose stable
held-out absolute value exceeds the declared margin. In this evaluation no
regime required DQN: the clinical benchmark retained the best fixed budget-feasible schedule, while
the controlled positive tasks selected the boosted fitted-Q policy.

DQN did learn positive value in the strengthened nonlinear control
(+0.1089, LCB +0.0872), clearing the
authorization margin against the best fixed budget-feasible schedule. It was not authorized because
it did not exceed the strongest simpler baseline: the lower bound on
DQN\,$-$\,boosted fitted-Q was -0.1155. This is not
equivalent to saying DQN learned nothing. Method \emph{necessity}, not mere
positivity, is the authorization target.

\paragraph{Method-selection interpretation.} The sequential extension
instantiates small-data method selection over an ordered policy-class
hierarchy: best fixed budget-feasible schedule, simple adaptive policy and deep
RL. PREACT-GATE uses held-out recoverability, stability and a practical margin
to decide whether escalation is justified. The output may therefore be a
simpler method, or a principled refusal to escalate, rather than compulsory
deployment of the most complex optimizer.
 
\end{document}